%% file: main.tex
\pdfoutput=1

\documentclass{alaya}
\usepackage{type1cm}
\input{preamble}

\title{StreamEvolve: Harness Evolution for Memory-Augmented Streaming Video Agents}
\input{authors}
\abstract{\input{sec/0_abstract}}

\begin{document}
\maketitle

\input{sec/1_intro}
\input{sec/2_related_works}
\input{sec/3_methods_}

\input{sec/4_experiments}
\input{sec/5_conclusion}

\bibliographystyle{assets/plainnat}
\bibliography{main}
\end{document}

%% file: preamble.tex
\usepackage[sc]{mathpazo}
\usepackage{adjustbox}
\usepackage{xspace}

\ifdefined\pdfsuppressptexinfo\pdfsuppressptexinfo=15\relax\fi

\newcommand{\fittable}[2]{\adjustbox{max width=#1}{#2}}

\usepackage{colortbl}
\usepackage{multirow}
\definecolor{ResultGroup}{RGB}{225,227,230}
\definecolor{ResultReference}{RGB}{245,245,245}
\definecolor{ResultOurs}{RGB}{222,237,253}

%% file: authors.tex
\author{
Sitong Gong\textsuperscript{1,2},
Tianyu Yan\textsuperscript{1,2},
Fangyuan Tu\textsuperscript{3},
Xinzhuo Yu\textsuperscript{1},
Xiang Ruan\textsuperscript{1}, \\
Huchuan Lu\textsuperscript{1},
Bo Zheng\textsuperscript{5},
Kaipeng Zhang\textsuperscript{2},
Yunzhi Zhuge\textsuperscript{1,\textdagger},
Yifei Huang\textsuperscript{2,4,\textdagger}
}

\affiliation{
\textsuperscript{1}Dalian University of Technology \\
\textsuperscript{2}Alaya Lab \\
\textsuperscript{3}Japan Advanced Institute of Science and Technology \\
\textsuperscript{4}Beihang University \\
\textsuperscript{5}Independent Researcher \\[3pt]
\textsuperscript{\textdagger}Corresponding authors.
}

\alayaLabLogotrue

%% file: sec/0_abstract.tex
Streaming video agents answer questions about the past from memories accumulated as the stream unfolds. However, an agent can fail to retrieve or use the memory even when the relevant evidence has been retained. Such failures are hard to repair: a wrong answer does not reveal whether the evidence is missing from memory or merely out of reach, and streaming single-pass agents cannot replay historical raw video to investigate.
We introduce \textbf{StreamEvolve} to automatically evolve the agent's memory-access harness, including retrieval tools, interface descriptions, and usage skills. Model parameters, memory construction, and primitive interfaces remain fixed. During offline development, a Failure Analyzer probes stored text and keyframes and reruns failed queries with reference-time hints to separate repairable access failures from memory limitations. A Harness Synthesizer translates recurring repair requirements into compositional retrieval tools with synchronized usage skills. Candidates are promoted only when they outperform fresh parent reruns on both video-disjoint development splits.
StreamEvolve sets new state-of-the-art results among streaming methods on StreamArena, with \textbf{53.2\%} and \textbf{41.7\%} in RTP and HR subsets, respectively, and generalizes to OVO-Bench and StreamingBench, attaining \textbf{66.64\%} Overall and \textbf{77.10\%} OSU accuracy. These results demonstrate that autonomous tool--skill evolution yields transferable memory-access capabilities without benchmark-specific evolution. Code is available at \href{https://github.com/SitongGong/StreamEvolve}{StreamEvolve}. 

%% file: sec/1_intro.tex
\section{Introduction}
\label{sec:intro}

\begin{figure*}[t]
    \centering
    \includegraphics[width=\textwidth]{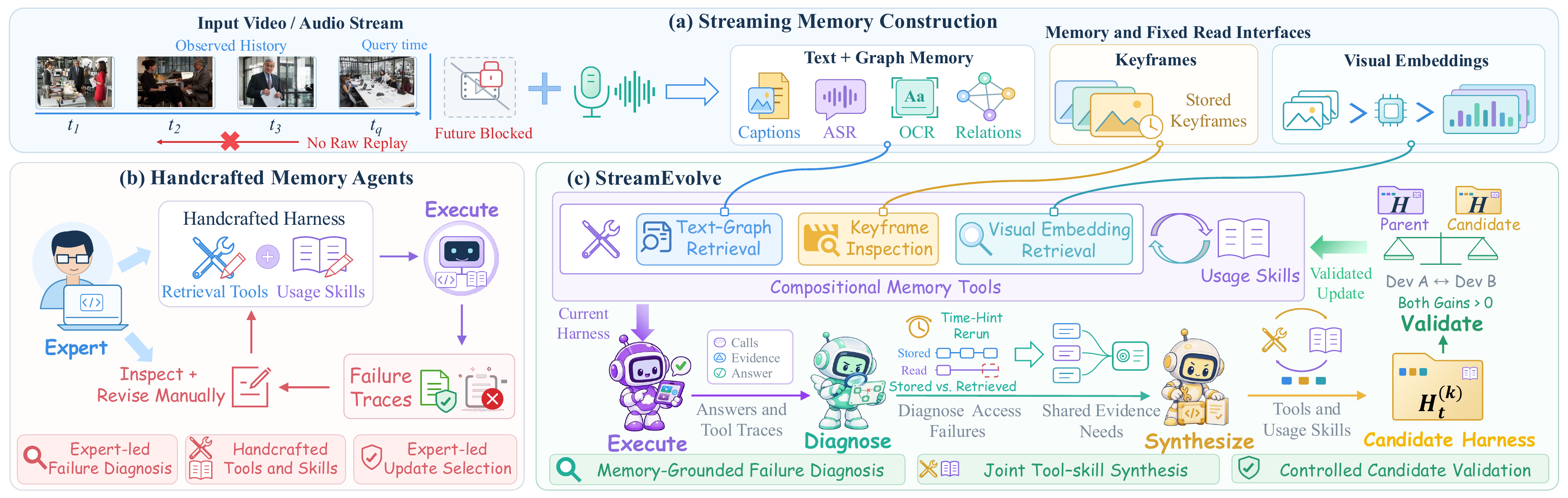}
    \vspace{-5mm}
    \caption{
    \textbf{Harness evolution over streaming memory.} (a) Streaming observations are incrementally organized into text--graph memory, stored keyframes, and visual embeddings. Historical raw-video replay and future information are unavailable. (b) Experts handcraft retrieval tools and usage skills. Failures require manual diagnosis, revision, and update selection. (c) StreamEvolve synthesizes tool--skill candidates from memory-grounded diagnoses and shared evidence needs. Controlled validation determines which complete candidate updates the retrieval harness.}
    \vspace{-3mm}
    \label{fig:teaser}
\end{figure*}

A streaming video assistant may be asked at any moment about something observed much earlier, such as a slogan shown during an opening or the person who spoke first~\cite{lin2024streamingbench,li2025ovobench,zhang2026streamarena,shi2026river}. Relevant evidence may appear briefly, precede a query by many events, or span separated moments. Memory-augmented agents retain textual descriptions, structured relations, and visual observations as the stream unfolds, supporting reasoning over this growing history~\cite{gong2026vinci2,gong2026grove,yeo2026worldmm}. In a single-pass streaming setting, historical raw video is unavailable for replay and future content remains unseen, making retained memory the basis for recovering past evidence (Fig.~\ref{fig:teaser} (a)).

Storing evidence, however, does not ensure that an agent can use it. Information distributed across memory views must first be located, connected, and inspected. These operations are governed by a memory-access \emph{harness}: retrieval tools, their interface descriptions, and usage skills that guide when and how to invoke them~\cite{yeo2026worldmm,gong2026vinci2,xie2026streamrag,yang2025streamagent}. The harness thus decides what the memory is worth: evidence stays unused if no tool can retrieve it or no skill triggers that tool. As shown in Fig.~\ref{fig:teaser} (b), such harnesses are typically built by hand: experts inspect failure traces, revise tools and skills, and decide which revision to keep.

Recent works ~\cite{xu2026videoharness,liang2026vidharness,ye2026videoresearcher} automate such loops, letting LLMs revise prompts, tools, or harness code from execution feedback. However, streaming adds two obstacles. First, a wrong answer does not reveal whether the evidence was never stored, stored but not retrieved, or retrieved but not used; only the last two are harness failures. Video-RSI~\cite{luo2026videorsi} resolves this by revisiting the source video, but for a streaming agent, replay is the wrong oracle even during development: it shows what happened, not what memory kept, so repairs derived from it can target evidence the agent will never reach. Second, revisions proposed from a few failures may simply fit them, and execution noise can masquerade as gains. Effective evolution therefore requires both memory-grounded diagnosis and controlled candidate validation.

To address these challenges, we introduce \textbf{StreamEvolve}, which combines memory-grounded failure diagnosis with controlled validation to evolve the agent’s memory-access harness (Fig.~\ref{fig:teaser} (c) and Fig.~\ref{fig:pipeline}). Model parameters, memory construction, and primitive interfaces remain fixed. During offline development, a \textit{Failure Analyzer} probes whether stored text and keyframes can answer each failed question and reruns the agent with a reference-time hint, separating access failures from memory limitations. A \textit{Harness Synthesizer} turns recurring access failures into compositional retrieval tools, each paired with its description and usage skill. A candidate is promoted only if it beats fresh reruns of its parent on each of two video-disjoint development splits that alternate between synthesis and checking.

We curate 582 development questions with videos disjoint from StreamArena, OVO-Bench, and StreamingBench, and evolve from an initial harness without historical-memory retrieval tools. Promotion relies solely on development performance. The frozen harness surpasses the human-designed reference on StreamArena, reaching 53.2\% RTP and 41.7\% HR. Further gains in Tool accuracy, OVO-Bench Overall, and StreamingBench OSU demonstrate the cross-benchmark generalization of automatically developed memory-access tools and skills.

Key contributions can be summarized as follows:
\begin{itemize}
    \item We introduce \textbf{StreamEvolve}, a framework for evolving streaming-memory retrieval harnesses through joint tool--skill updates, with model parameters, memory construction, and memory-access interfaces fixed.
    \item We develop a procedure that extracts shared evidence needs through memory-grounded diagnosis, synthesizes compositional tool--skill candidates, and selects candidates through alternating development partitions.
    \item We demonstrate cross-benchmark generalization on StreamArena, OVO-Bench, and StreamingBench, validating the transferability of evolved memory-access tools and skills with the harness frozen and without benchmark-specific evolution.
\end{itemize}

%% file: sec/2_related_works.tex
\section{Related Work}
\label{sec:related}

\subsection{Streaming Video Understanding.}
Streaming video understanding requires interpreting continuously arriving audiovisual observations using only information available at the query time. StreamingBench~\cite{lin2024streamingbench} and OVO-Bench~\cite{li2025ovobench} evaluate understanding at query timestamps; StreamArena extends evaluation to hour-scale interaction and introduces StreamMind~\cite{zhang2026streamarena}. Following VideoLLM-online~\cite{chen2024videollmonline}, StreamForest organizes event-memory trees~\cite{zeng2026streamforest}, StreamRAG retrieves event-aware context~\cite{xie2026streamrag}, and ThinkStream incrementally reasons through a Watch--Think--Speak paradigm~\cite{liu2026thinkstream}.

\subsection{Memory-based Video Understanding.}
Memory-based approaches organize video history into reusable representations for retrieval and reasoning beyond the current context. MovieChat~\cite{song2024moviechat} and MA-LMM~\cite{he2024malmm} retain historical visual information. Video-RAG and VideoRAG variants retrieve auxiliary text, video content, and graph-grounded evidence~\cite{luo2025videorag,jeong2025videorag,ren2026videorag}; EgoRAG supports egocentric recall~\cite{yang2025egolife}. WorldMM combines multimodal stores with agentic retrieval~\cite{yeo2026worldmm}. Vinci2 integrates multi-scale summaries, a semantic graph, and visual archives~\cite{gong2026vinci2}, while GROVE pairs temporal memory strata with dedicated access skills~\cite{gong2026grove}.

\subsection{Self-Evolving Agents.}
Self-evolving agents revise prompts, skills, or executable components based on feedback from task executions. Voyager accumulates executable skills~\cite{wang2023voyager}, GEPA evolves prompts~\cite{agrawal2026gepa}, and Meta-Harness searches harness code~\cite{lee2026metaharness}. SkillOS learns skill curation~\cite{ouyang2026skillos}; MemSkill evolves memory-construction skills and learns their selector~\cite{zhang2026memskill}. For video, VideoHarness-RSI and VidHarness optimize executable harnesses~\cite{xu2026videoharness,liang2026vidharness}, AutoSkill discovers and routes frame-selection programs~\cite{hu2026autoskill}, and Homer updates instructional skills over hierarchical memory~\cite{ji2026homer}. VideoResearcher develops tools around perception calls~\cite{ye2026videoresearcher}; Video-RSI uses video reinspection to guide harness revision~\cite{luo2026videorsi}. StreamEvolve focuses on diagnosis-guided evolution of memory-access tools and usage policies over fixed streaming-memory interfaces.

%% file: sec/3_methods_.tex
\section{Methodology}
\label{sec:method}

\subsection{System Overview}
\label{sec:formulation}
Given an audiovisual stream $V$ and a question $q_\tau$ arriving at timestamp $\tau$, the executor receives recent observations $O_\tau$, comprising up to five frames and the preceding ten-second ASR transcript. Historical memory $\mathcal M_\tau$ accumulates from $V_{\leq\tau}$, but the initial harness $H_0$ has no retrieval tools for accessing it.
At evolution round $t$, the harness $H_t=(\mathcal F_t,\mathcal D_t,\mathcal P_t)$ contains executable retrieval tools $\mathcal F_t$, their schemas and descriptions $\mathcal D_t$, and tool-use skills $\mathcal P_t$. 
The Streaming Executor with frozen parameters $\theta$ generates answers by 
\begin{equation}
    (\hat y_{t,\tau},\mathcal T_{t,\tau})
    =\operatorname{Exec}_{\theta}(q_\tau,O_\tau,\mathcal M_\tau;H_t),
    \label{eq:streaming-execution}
\end{equation}
where $\hat y_{t,\tau}$ represents the predicted answer and $\mathcal T_{t,\tau}$ records tool calls, returned evidence or errors, and the answer. The harness is fixed within each question.

\begin{figure*}[t]
    \centering
    \includegraphics[width=0.95\textwidth]{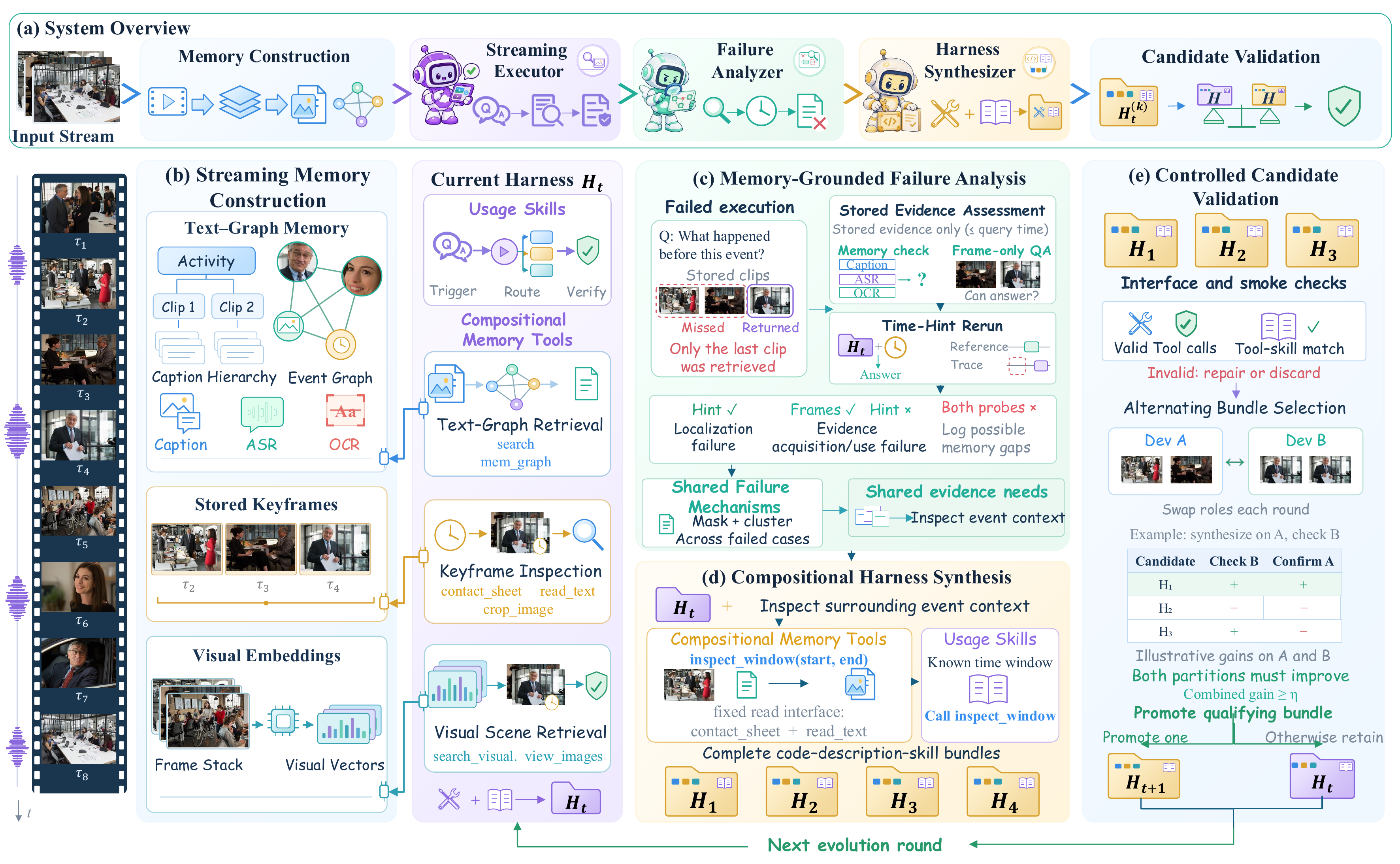}
    \vspace{-3mm}
    \caption{
    \textbf{Development loop of StreamEvolve.} (a) The overview connects memory construction, execution, diagnosis, synthesis, and validation. (b) Heterogeneous memories accumulate timestamped evidence behind fixed read interfaces that enforce query-time availability. (c) Stored-memory probes compare retained evidence with failed execution traces. Actionable diagnoses are abstracted into shared evidence needs. (d) Compositional tools, descriptions, and usage skills are jointly synthesized into complete candidate bundles. (e) Candidates are compared with fresh parent controls across alternating development partitions. One qualifying bundle is promoted, or the current harness is retained.}
    \vspace{-3mm}
    \label{fig:pipeline}
\end{figure*}

The harness development loop is illustrated in Fig.~\ref{fig:pipeline} (a). We incrementally organize the incoming audiovisual stream into multimodal memory, accessible through fixed read interfaces (Sec.~\ref{sec:memory}). The Failure Analyzer extracts shared evidence needs $\mathcal R_t$ from failed development executions (Sec.~\ref{sec:diagnosis}). These requirements guide the Harness Synthesizer in jointly updating retrieval tools, tool descriptions, and usage skills (Sec.~\ref{sec:synthesis}). At evolution round $t$, candidate generation and parent selection are summarized as
\begin{equation}
\begin{aligned}
    \mathcal C_t
    &=\operatorname{Synthesize}(H_t,\mathcal R_t),\\
    H_{t+1}
    &=\operatorname{Select}(\{H_t\}\cup\mathcal C_t;\mathcal D_{\mathrm{dev}}),
\end{aligned}
\label{eq:harness-evolution}
\end{equation}
where $\mathcal C_t=\{H_t^{(k)}\}_{k=1}^{K}$ contains $K$ candidate harnesses and $\mathcal D_{\mathrm{dev}}$ denotes the development set. 
Selection validates complete candidate bundles on two video-disjoint development partitions with alternating synthesis and checking roles, requiring improvement on both for promotion and retaining $H_t$ if none qualifies (Sec.~\ref{sec:selection}).
The executor, analyzer, and synthesizer are distinct roles that may share frozen backend models. Memory construction and memory-read interfaces remain fixed throughout evolution.

\subsection{Streaming Memory Construction}
\label{sec:memory}

Without raw-video replay, the agent must locate and verify past evidence from retained memory. We sample the stream at 1 FPS in 10-second clips and build three complementary memory groups (Fig.~\ref{fig:pipeline} (b)).

\noindent\textbf{Text--Graph Memory.}
For semantic recall across temporal scales, a frozen VLM captions sampled frames and summarizes clips using their images and aligned ASR. We store captions in 2-second records and aggregate clip descriptions into activities, closed at a detected boundary.
In parallel, we extract entity/event nodes, states, relations, and OCR from the same inputs. We timestamp these facts from source frames or clips and link recurring entities and continuing events across clips using similarity matching and model verification. This memory can be read through keyword/semantic search, temporal reads, and graph expansion.

\noindent\textbf{Stored Keyframes.}
To retain visual details for inspection, we prioritize event-evidence midpoints, then fill remaining slots using HSV-histogram changes after redundancy filtering. We store at most five frames per clip, accessible by identifier or time window, contact sheets, and local crops.

\noindent\textbf{Visual Embeddings.}
To locate clips by appearance, the VLM2Vec-V2.0~\cite{meng2025vlm2vec} encoder $E_{\mathrm v}$ maps sampled frames $F_i$ from clip $i$ to $\mathbf z_i=E_{\mathrm v}(F_i)$. We retrieve clips by cosine similarity to text queries encoded in the same space and return their stored-keyframe identifiers. 

Each record $m$ becomes readable at availability time $a(m)$, when its required source observations have arrived. All interfaces restrict reads to
\begin{equation}
    \mathcal M_\tau=\{m\in\mathcal M\mid a(m)\leq\tau\},
    \label{eq:causal-memory}
\end{equation}
where $\mathcal M$ includes text, images, summaries, and graph links. Returned timestamps and source identifiers connect evidence across memory groups. The fixed read interfaces are not directly exposed to the Streaming Executor, which accesses historical memory only through evolved tools that invoke them.

\subsection{Memory-Grounded Failure Analysis}
\label{sec:diagnosis}
The Failure Analyzer first checks whether retained evidence support the answer, then tests whether temporal guidance recovers a failed answer (Fig.~\ref{fig:pipeline} (c)). For each selected failed case $i$ at evolution round $t$, it receives question $q_i$, reference answer $y_i$, query time $\tau_i$, parent trace $\mathcal T_{t,i}$, and reference evidence times $S_i$ when annotated or derivable. 

\noindent\textbf{Stored Evidence Assessment.}
To assess whether stored memory contains evidence supporting the answer, we examine textual and visual evidence independently of failed retrieval.
For textual evidence, we perform a \emph{memory check} by reading captions, ASR, and OCR near $S_i$. We provide the analyzer with these excerpts and a textual-support indicator based on token overlap with $y_i$, offering a heuristic cue to retained answer-related information.
For visual evidence, \emph{frame-only question answering} tests whether the retained images support answering. The frozen executor describes $\mathcal K_i$, comprising stored keyframes near $S_i$ and recent frames before $\tau_i$, and predicts an answer $\hat y_i^{\mathrm{frm}}$ without receiving $y_i$.

\noindent\textbf{Time-Hint Rerun.}
To test whether temporal localization explains the failure, we append a reference-time hint from $S_i$ to $q_i$, obtaining $\tilde q_i$, and rerun parent harness $H_t$ with unchanged observations $O_{\tau_i}$, accessible memory $\mathcal M_{\tau_i}$, and execution budget:
\begin{equation}
    (\hat y_i^{\mathrm{hint}},\mathcal T_i^{\mathrm{hint}})
    =\operatorname{Exec}_{\theta}(\tilde q_i,O_{\tau_i},\mathcal M_{\tau_i};H_t).
    \label{eq:diagnostic-probes}
\end{equation}
Here, $\hat y_i^{\mathrm{hint}}$ and $\mathcal T_i^{\mathrm{hint}}$ denote the rerun's answer and execution trace. We also check whether timestamps returned in the original trace $\mathcal T_{t,i}$ approach $S_i$, providing a supporting cue to temporal coverage.

The standard grader evaluates $\hat y_i^{p}$ against $y_i$, yielding $b_i^{p}\in\{0,1\}$ for $p\in\{\mathrm{frm},\mathrm{hint}\}$, where $1$ denotes a correct answer. A result of $b_i^{\mathrm{hint}}=1$ suggests a temporal localization failure. When $(b_i^{\mathrm{frm}},b_i^{\mathrm{hint}})=(1,0)$, retained keyframes support answering, but the harness still fails to acquire or use that evidence despite temporal guidance. Cases with $(b_i^{\mathrm{frm}},b_i^{\mathrm{hint}})=(0,0)$ and no textual support from the memory check are logged as possible memory/perception limitations. These diagnostic cues guide the subsequent analysis of shared failure mechanisms.

\noindent\textbf{Shared Failure Mechanisms.}
For cases indexed by $\mathcal I_t$, the analyzer combines the failed trace with probe reports $\mathcal Z_i$, containing retained evidence and probe outcomes, to describe the failure mechanism, required evidence, and a proposed remedy. To reduce instance-specific dependence, we instruct the analyzer to describe transferable mechanisms rather than answer-specific solutions, and then apply a deterministic masking operation to spans shared with the case's question, answer, options, or reference hints.
A separate model call groups the masked diagnoses by mechanism and evidence need to identify recurring repair requirements:
\begin{equation}
\begin{aligned}
    \tilde d_i&=\operatorname{Mask}_i\!\left(
      \operatorname{Analyze}(q_i,y_i,\mathcal T_{t,i},\mathcal Z_i)\right),\\
    \mathcal G_t&=\operatorname{Cluster}(\{\tilde d_i\}_{i\in\mathcal I_t}).
\end{aligned}
\label{eq:shared-evidence-needs}
\end{equation}
Here, $\tilde d_i$ represents a masked diagnosis and $\mathcal G_t$ contains clusters with supporting cases, shared requirements and whether tool or skill revisions could address the problem. Clusters judged repairable through tools or skills form $\mathcal R_t$, prioritized by supporting videos, then cases, and passed to synthesis. These requirements guide candidate synthesis without assigning tools to predefined question categories.

\subsection{Compositional Harness Synthesis}
\label{sec:synthesis}
The Harness Synthesizer receives parent $H_t$, prioritized requirements $\mathcal R_t$, specifications of the fixed memory-read interfaces, and prior-round feedback. It generates $K$ complete candidate bundles $\mathcal C_t=\{H_t^{(k)}\}_{k=1}^{K}$, assigning candidates different focus clusters and memory-view priorities (Fig.~\ref{fig:pipeline}(d)). Each bundle updates tools, descriptions, and skills together, inheriting unchanged parent components. 

\noindent\textbf{Compositional Memory Tools.}
The synthesizer translates each shared evidence need into an executable retrieval tool, defined by a name, an input schema, a description, and executable code. The schema specifies the required arguments, while the description explains the tool's evidence target and returned information. The code composes at most two distinct memory-read interfaces, to filter, rank, expand, merge, or order stored evidence. Returned timestamps and source identifiers allow the executor to connect evidence across memory sources and plan subsequent reads. Tools cannot modify memory, replay raw video, or invoke models internally. Each candidate adds at most three tools and repairs at most three existing tools.

\noindent\textbf{Synchronized Usage Skills.}
For each added tool, the synthesizer inserts its name and invocation conditions into the usage policy. When a repair changes a tool's interface or applicability, it updates the corresponding skill. These edits preserve recent-observation priority for current-scene questions and leave other instructions unchanged. 
As Fig.~\ref{fig:pipeline} (d) illustrates, \texttt{inspect\_window} retrieves stored frames and text, paired with a skill that triggers when a candidate interval is known.
The subsequent validation evaluates the complete code--description--skill bundle.

\subsection{Controlled Candidate Validation}
\label{sec:selection}
To ensure that proposed revisions are executable before evaluating their effect on answering, candidates undergo schema, memory-view-coverage, and skill-reference checks, followed by smoke tests on stored-memory inputs. Invalid candidates receive bounded repair feedback and are discarded if checks still fail (Fig.~\ref{fig:pipeline}(e)).

\noindent\textbf{Development Partition Scoring.}
We partition development data $\mathcal D_{\mathrm{dev}}$ by video into disjoint sets $\mathcal A$ and $\mathcal B$. Let $C(H;S)$ count correct answers on partition $S$. We obtain two fresh parent measurements, $C_t^{(1)}(S)$ and $C_t^{(2)}(S)$, from an unchanged execution and a no-edit replica with a task-irrelevant formatting marker. Candidate gain is measured against their mean:
\begin{equation}
    \Delta_S(H')=C(H';S)-\tfrac12\!\left[C_t^{(1)}(S)+C_t^{(2)}(S)\right].
    \label{eq:paired-gain}
\end{equation}

\noindent\textbf{Alternating Bundle Selection.}
To assess whether revisions improve answering beyond their synthesis cases, we initially use $\mathcal A$ for diagnosis and synthesis and $\mathcal B$ for candidate checking. Candidates with $\Delta_{\mathcal B}(H')>0$ proceed to confirmation on $\mathcal A$. The partitions exchange roles each round, and both stages use ordinary question inputs without diagnostic hints. Both partitions remain development data reused across rounds.

A candidate must improve both partitions and reach a minimum combined gain. 
Let $\Delta_{\mathrm{all}}(H')=\Delta_{\mathcal A}(H')+\Delta_{\mathcal B}(H')$, the eligible set is
\begin{equation}
\begin{aligned}
\mathcal C_t^+=\{H'\in\mathcal C_t\mid {}&
\Delta_{\mathcal A}(H')>0,\ \Delta_{\mathcal B}(H')>0,\\
&\Delta_{\mathrm{all}}(H')\geq\eta\},
\end{aligned}
\label{eq:promotion}
\end{equation}
where $\eta$ represents the required combined gain in correct-answer counts. We promote the eligible bundle with the largest $\Delta_{\mathrm{all}}$, or retain $H_t$ if none qualifies. Promoting a complete bundle without merging candidates preserves the tested combination of code, descriptions, and usage skills. After $T$ rounds, $H^\star=H_T$ is frozen for held-out evaluation while memory continues to grow under Eq.~\ref{eq:causal-memory}.

%% file: sec/4_experiments.tex
\section{Experiments}

\subsection{Experimental Setup}

\noindent\textbf{Development Set Construction. }
We curate 582 development questions from 196 videos drawn from RIVER~\cite{shi2026river}, OneStreamer~\cite{zeng2026onestreamer}, and OmniAssistBench~\cite{sun2026omniassistbench}, including 48 temporally unanswerable cases to assess unsupported responses. The pool covers historical recall, real-time perception, multimodal evidence, counting, and procedural ordering. We convert 60 RIVER recall questions to open-ended format to reduce answer-option cues, retaining the original correct-option text as the reference answer, and filter questions for sufficient stored-memory coverage. After removing development videos that overlap with the test sets at the original-video level, we split the development set into video-disjoint partitions $\mathcal A$ (104 videos, 304 questions) and $\mathcal B$ (92 videos, 278 questions), each including 24 unanswerable cases. All questions from the same original video remain in one partition. Further construction details are provided in the Appendix.

\noindent\textbf{Benchmarks and Metrics.}
We evaluate StreamEvolve on three streaming video benchmarks.
StreamArena~\cite{zhang2026streamarena} contains 3,646 open-ended questions over 243 videos averaging 88.8 minutes. Following the official evaluation protocol, we use Gemini 3.1 Pro for binary correctness judgments against reference answers. We report real-time perception (RTP), historical retrospection (HR), and tool-use (Tool) accuracy, with HR further divided into four evidence-to-query horizons.
OVO-Bench~\cite{li2025ovobench} contains 3,100 questions over 644 videos and 12 tasks grouped into real-time visual perception, backward tracing, and forward active responding. We report task accuracy, category averages, and their macro-average as Overall.
StreamingBench~\cite{lin2024streamingbench} contains 4,500 timestamped questions over 900 videos, spanning 18 tasks. We evaluate its Real-Time Visual Understanding (RTVU) and Omni-Source Understanding (OSU) subsets, which assess online visual reasoning and audiovisual evidence integration, respectively.

\noindent\textbf{Implementation Details.}
The Streaming Executor uses Qwen3.8-27B-FP8~\cite{qwen38}, while the Failure Analyzer and Harness Synthesizer use DeepSeek-V4-Pro. Throughout evolution and evaluation, the executor uses temperature 0, receives up to five recent frames and the preceding ten-second ASR transcript, and performs at most six tool-use turns per question, with up to three calls per turn. All harness-evolution experiments run for five rounds, with four complete candidate harnesses proposed per round. Harness evolution and selection rely solely on development-set results. During held-out evaluation, the selected harness is frozen and retrieves historical evidence only from memory available at query time, without raw-video replay. All experiments are condected on NVIDIA H20 GPUs.

\subsection{Main Results}
\input{Tables/streamarena}

\input{Tables/ovo_streambench}

\input{Tables/ablation_development_compact}
\input{Tables/ablation_evaluation_compact}

\noindent\textbf{StreamArena.}
On StreamArena, StreamEvolve outperforms StreamMind by 8.7, 6.8, and 3.0 points on RTP, HR, and Tool, respectively (Table~\ref{tab:streamarena}). With the same executor and memory, it also improves HR and Tool accuracy by 1.4 and 1.2 points over the human-designed harness, which uses manually written instructions to guide the executor in invoking fixed memory-read interfaces. The evolved harness achieves 37.4\% on L4, supporting historical recall beyond thirty minutes. All variants share fixed web-search tools for Tool questions, where better retrieval of video cues may aid external lookup despite the absence of Tool-specific development questions. These results support automatically developing transferable memory-access tools and skills that reach expert-designed harness performance without manual revision.

\noindent\textbf{OVO-Bench and StreamingBench.}
On OVO-Bench, StreamEvolve obtains the best overall accuracy (66.64\%) across all compared methods (Table~\ref{tab:ovo}), surpassing the initial and human-designed harnesses by 1.63 and 0.59 points, respectively. Evolution improves forward active responding by 6.93 points and EPM and ASI by 4.38 and 2.70 points, although HLD and real-time accuracy decline. Retrieved but irrelevant evidence may distract current-scene reasoning and encourage unsupported answers on HLD questions. On StreamingBench, RTVU and OSU increase from 81.88\% to 83.00\% and from 76.30\% to 77.10\%, respectively. These results support cross-benchmark transfer while suggesting that stronger retrieval requires careful evidence selection.

\subsection{Ablation Studies}
\label{sec:ablations}
We ablate five aspects of StreamEvolve: initial input priors, compositional harness synthesis, memory-grounded failure analysis, controlled candidate validation, and compositional memory tools. We report StreamArena RTP and HR accuracy across four recall horizons, keeping other settings fixed within each comparison. We also assess cross-model generalization by transferring the evolved harness without further evolution.

\noindent\textbf{Executor Input Settings.}
Table~\ref{tab:abl-inputs} varies the executor's initial inputs: recent frames, the preceding ten-second ASR transcript, and detailed interface guidance. Guidance denotes fixed documentation of memory interfaces, arguments, and outputs, distinct from evolved usage skills. Combining ASR and guidance achieves the highest HR (41.7\%) and RTP (53.2\%), supporting the complementary value of recent speech and interface information.

\begin{figure*}
    \centering
    \includegraphics[width=1\linewidth]{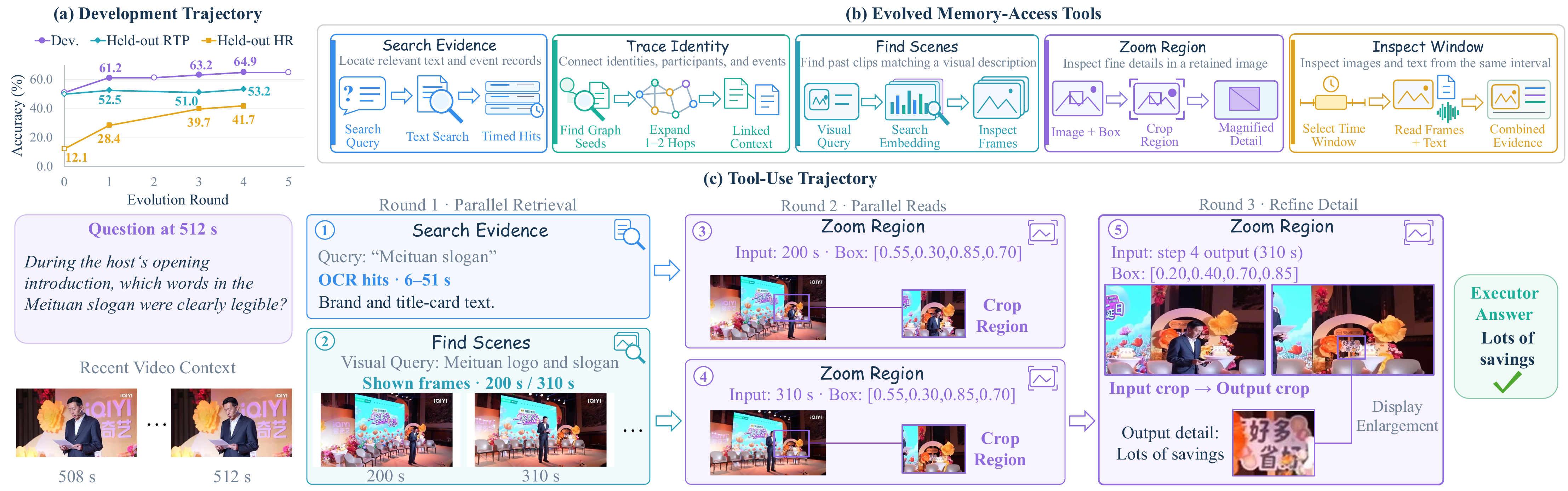}
    \vspace{-3mm}
    \caption{\textbf{Harness evolution trajectory and case study.}
(a) Development and held-out StreamArena RTP/HR accuracy across evolution rounds. Filled markers indicate promoted harnesses, and hollow markers indicate the initial or retained harness. 
(b) Five evolved memory-access tools and their operations.
(c) A StreamArena example combining historical retrieval and progressive inspection of stored keyframes. }
\vspace{-3mm}
    \label{fig:qualitative}
\end{figure*}

\noindent\textbf{Compositional Harness Synthesis.}
Table~\ref{tab:abl-components} compares evolving tools $\mathcal F$ alone or together with interface descriptions $\mathcal D$ and usage skills $\mathcal P$. Joint evolution achieves the highest RTP (53.2\%) and HR average (41.7\%), improving RTP by 1.5 points over tools alone. Adding descriptions to tool--skill evolution raises HR from 39.7\% to 41.7\%, highlighting the value of aligning interface information with evolving retrieval operations and invocation guidance.

\noindent\textbf{Memory-Grounded Failure Analysis.}
Table~\ref{tab:abl-diagnosis} ablates five components of memory-grounded failure analysis. Removing the memory check reduces HR and RTP by 1.2 and 3.8 points, while removing frame-only QA lowers them by 1.1 and 0.3 points, supporting complementary textual and visual evidence assessment. Removing the time-hint rerun causes larger drops of 1.9 and 6.1 points, highlighting temporal guidance for diagnosing localization failures. Without clustering or masking, HR falls to 39.2\% or 40.6\%, respectively, supporting the abstraction and aggregation of diagnoses into reusable repair requirements.

\noindent\textbf{Controlled Candidate Validation.}
Table~\ref{tab:abl-validation} compares alternating partition roles with pooled diagnosis from $\mathcal A\cup\mathcal B$ and fixed synthesis/checking roles. Both variants retain fresh parent controls and two-partition scoring. Pooled diagnosis yields 39.5\% HR and 50.2\% RTP, below the full procedure by 2.2 and 3.0 points, while fixed partition roles yield 40.0\% HR and 49.8\% RTP. These results favor separating current-round synthesis cases from checking videos and alternating their roles, improving transfer of the selected harness to StreamArena.

\noindent\textbf{Compositional Memory Tools.}
We disable one historical memory-access family at a time in the frozen harness, keeping recent inputs fixed and performing no further evolution (Table~\ref{tab:abl-memory}). Removing text--graph access causes the largest HR drop, from 41.7\% to 29.0\%. Its tools, \texttt{search\_evidence} and \texttt{trace\_identity}, provide temporal anchors and entity/event context that guide subsequent reads. Removing stored-keyframe or visual-embedding access also lowers HR to 39.8\%, highlighting their contributions to detail inspection and visual localization, respectively. These results support complementary use of all three memory-access families for historical recall.

\noindent\textbf{Cross-Model Harness Transfer.}
We transfer the harness evolved with Qwen3.8-27B unchanged to Qwen3.5-9B and Gemini-3.1-Flash-Lite, without further evolution (Table~\ref{tab:transfer}). HR reaches 23.6\% and 29.9\%, compared with 22.2\% and 30.4\% for the human-designed harness, respectively. These comparable results support robust transfer of historical-access procedures across model scales and families. Relative to initialization, both models improve across all four recall horizons, with L4 rising from 2.7\% to 24.2\% on Qwen and from 5.5\% to 30.8\% on Gemini. RTP increases by 2.7 points on Gemini but decreases by 8.0 on Qwen, indicating executor-dependent effects on current-scene perception.

\subsection{Qualitative Analysis}
\noindent\textbf{Tool Evolution Outcomes.}
Fig.~\ref{fig:qualitative}(a) shows development accuracy rising from 50.9\% to 64.9\%, with promotions at rounds 1, 3, and 4. Held-out HR increases from 12.1\% to 28.4\%, 39.7\%, and 41.7\% across these promotions. Later promotions thus add 13.3 points beyond the first-round introduction of retrieval tools, supporting consistent recall gains from successive harness refinements. RTP reaches 53.2\%, with an intermediate dip. Panel (b) presents five complementary tools for textual search, entity--event context expansion, visual retrieval, image cropping, and joint image--text inspection, providing reusable operations for locating, connecting, and inspecting retained evidence.

\noindent\textbf{Tool-Use Case Study.}
Fig.~\ref{fig:qualitative} (c) illustrates how these operations support a question about a slogan shown during the opening introduction. The executor invokes Search Evidence and Find Scenes in parallel. Text search returns brand-related OCR at 6--51 s, while visual retrieval finds stored frames at 200 s and 310 s. It then crops the visual candidates in parallel and refines the 310 s crop to read \textit{Lots of savings}. This sequence combines historical scene retrieval with progressive detail inspection, grounding the final answer in stored visual evidence.

%% file: Tables/streamarena.tex
\begin{table}[t]
\centering
\caption{\textbf{Results on StreamArena.}
w/o Evo and H.D. denote StreamEvolve with initial and human-designed harness, respectively.
HR Avg. is computed over all HR questions (micro-average), following StreamArena. 
}
\label{tab:streamarena}
\vspace{-2mm}
\begingroup
\footnotesize
\setlength{\tabcolsep}{3pt}
\renewcommand{\arraystretch}{1.2}

\fittable{\columnwidth}{
\begin{tabular}{lccccccc} %
\toprule
\multirow{2}{*}{Method}
& \multirow{2}{*}{RTP$\uparrow$}
& \multicolumn{5}{c}{HR$\uparrow$}
& \multirow{2}{*}{Tool$\uparrow$} \\
\cmidrule(lr){3-7}
& & Avg. & L1 & L2 & L3 & L4 & \\
\midrule

\rowcolor{ResultGroup}
\multicolumn{8}{l}{\textbf{Human references}} \\
\rowcolor{ResultReference}
Human (rewatching)
& 91.8 & 80.7 & 84.2 & 82.1 & 79.5 & 75.8 & 95.2 \\
\rowcolor{ResultReference}
Human (streaming)
& 91.8 & 63.4 & 78.6 & 68.9 & 56.4 & 45.1 & 95.2 \\
\midrule

\rowcolor{ResultGroup}
\multicolumn{8}{l}{\textbf{Offline turn-based models}} \\
\rowcolor{ResultReference}
Qwen3.5-397B-A17B~\cite{team2026qwen3}
& 44.1 & 41.5 & 44.2 & 47.3 & 39.5 & 30.4 & 62.2 \\
\rowcolor{ResultReference}
MiMo-V2.5~\cite{mimov25}
& 38.0 & 35.8 & 29.3 & 45.5 & 31.9 & 28.7 & 47.9 \\
\rowcolor{ResultReference}
Kimi-K2.6
& 47.9 & 43.8 & 42.5 & 53.3 & 38.4 & 33.1 & 60.9 \\
\rowcolor{ResultReference}
Gemini 3.5 Flash
& 51.3 & 51.4 & 45.8 & 57.8 & 51.4 & 45.3 & 70.8 \\
\rowcolor{ResultReference}
Qwen3.5-Omni~\cite{team2026qwen3}
& 41.8 & 35.8 & 31.5 & 44.8 & 34.1 & 25.4 & 49.4 \\
\midrule

\rowcolor{ResultGroup}
\multicolumn{8}{l}{\textbf{Streaming methods}} \\

AURA-8B~\cite{lu2026aura}
& 28.1 & 22.7 & 25.4 & 27.0 & 24.3 & 10.5 & -- \\

MiniCPM-o-4.5~\cite{cui2026minicpm}
& 22.1 & 9.8 & 10.5 & 13.3 & 7.6 & 5.0 & 17.1 \\

VST~\cite{guan2026video}
& 24.0 & 21.2 & 22.1 & 24.8 & 23.2 & 11.6 & -- \\

StreamForest-7B~\cite{zeng2026streamforest}
& 17.9 & 14.4 & 19.3 & 13.6 & 14.1 & 11.0 & -- \\

ThinkStream-3B~\cite{liu2026thinking}
& 8.0 & 7.5 & 12.2 & 7.9 & 5.4 & 4.4 & 1.8 \\

StreamMind-397B-A17B~\cite{zhang2026streamarena}
& 44.5 & 34.9 & 31.5 & \underline{46.7} & 34.6 & \underline{17.1} & 56.1 \\
\midrule

\rowcolor{ResultGroup}
\multicolumn{8}{l}{\textbf{Ours}} \\

\rowcolor{ResultOurs}
StreamEvolve-27B (w/o Evo)
& 49.8 &  12.1 & 15.5 & 13.3 & 12.0 & 6.6 & 56.9 \\

\rowcolor{ResultOurs}
StreamEvolve-27B (H.D.)
&  \underline{52.9} & \underline{40.3} & \underline{33.1} & 43.0 & \textbf{45.1} & \textbf{37.4} & \underline{57.9} \\

\rowcolor{ResultOurs}
\textbf{StreamEvolve-27B}
& \textbf{53.2} & \textbf{41.7} & \textbf{34.3} & \textbf{47.9} & \underline{42.4} & \textbf{37.4} & \textbf{59.1} \\
\bottomrule
\end{tabular}
\vspace{-8mm}
}
\endgroup
\end{table}

%% file: Tables/ovo_streambench.tex
\begin{table*}[t]
\centering
\caption{\textbf{Results on OVO-Bench and StreamingBench.}
RTVU and OSU denote StreamingBench's Real-Time Visual Understanding
and Omni-Source Understanding, respectively. All denotes accuracy over all questions in each StreamingBench subset.
Avg. denotes the macro-average across tasks within each OVO-Bench category.}
\vspace{-3mm}
\label{tab:ovo}
\begingroup
\footnotesize
\setlength{\tabcolsep}{3.6pt}
\renewcommand{\arraystretch}{1.12}
\fittable{\textwidth}{%
\begin{tabular}{@{}lc*{12}{c}@{}}
\toprule
\multirow{3}{*}{Method}
& \multirow{3}{*}{\shortstack{\#Frames\\OVO / SB}}
& \multicolumn{2}{c}{\textbf{StreamingBench}$\uparrow$}
& \multicolumn{10}{c}{\textbf{OVO-Bench}$\uparrow$} \\
\cmidrule(lr){3-4}\cmidrule(lr){5-14}
& & RTVU & OSU & Real-Time
& \multicolumn{4}{c}{Backward}
& \multicolumn{4}{c}{Forward}
& Overall \\
\cmidrule(lr){3-4}\cmidrule(lr){5-5}
\cmidrule(lr){6-9}\cmidrule(lr){10-13}\cmidrule(lr){14-14}
& & All & All & Avg.
& EPM & ASI & HLD & Avg.
& REC & SSR & CRR & Avg. & Avg. \\
\midrule
\rowcolor{ResultGroup}
\multicolumn{14}{l}{\textbf{Human}} \\
\rowcolor{ResultReference}
Human & --
& 91.46 & 90.26
& 93.20 & 92.59 & 93.02 & 91.37 & 92.33
& 95.48 & 89.67 & 93.56 & 92.90 & 92.81 \\
\midrule
\rowcolor{ResultGroup}
\multicolumn{14}{l}{\textbf{Proprietary models (offline)}} \\
\rowcolor{ResultReference}
Gemini 1.5 Pro~\cite{geminiteam2024gemini15} & 1 fps
& 75.69 & 60.22
& 69.32 & 58.59 & 76.35 & 52.64 & 62.54
& 35.53 & 74.24 & 61.67 & 57.15 & 63.00 \\
\rowcolor{ResultReference}
GPT-4o~\cite{openai2024gpt4o} & 64
& 73.28 & 44.50
& 64.46 & 57.91 & 75.68 & 48.66 & 60.75
& 27.58 & 73.21 & 59.40 & 53.40 & 59.54 \\
\midrule
\rowcolor{ResultGroup}
\multicolumn{14}{l}{\textbf{Open-source offline models}} \\
LLaVA-Video-7B~\cite{zhang2025llavavideo} & 64 / --
& -- & --
& 63.52 & 56.23 & 57.43 & 7.53 & 40.40
& 34.10 & 69.95 & 60.42 & 54.82 & 52.91 \\
LLaVA-OV-7B~\cite{li2025llavaonevision} & 64 / 32
& 71.12 & 38.40
& 64.02 & 54.21 & 55.41 & 21.51 & 43.71
& 25.64 & 67.09 & 58.75 & 50.50 & 52.74 \\
Qwen2-VL-7B~\cite{wang2024qwen2vl}
& \shortstack{64 / 1 fps}
& 69.04 & 34.90
& 55.98 & 47.81 & 35.48 & \underline{56.08} & 46.46
& 31.66 & 65.82 & 48.75 & 48.74 & 50.39 \\
InternVL-V2-8B~\cite{chen2024internvl} & 64 / 16
& 63.72 & 35.80
& 60.39 & 48.15 & 57.43 & 24.73 & 43.44
& 26.50 & 59.14 & 54.14 & 46.60 & 50.15 \\
Qwen3-Omni-30B-A3B~\cite{xie2026streamov} & 64 / 1 fps
& 77.9 & 61.0
& 68.8 & 57.9 & 67.6 & 37.8 & 55.1
& 37.7 & 70.0 & \underline{62.9} & \textbf{56.9} & 60.3 \\
\midrule
\rowcolor{ResultGroup}
\multicolumn{14}{l}{\textbf{Open-source online models}} \\
Flash-VStream-7B~\cite{zhang2024flashvstream} & 1 fps / --
& 23.23 & 26.00
& 28.37 & 39.06 & 37.16 & 5.91 & 27.38
& 8.02 & 67.25 & 60.00 & 45.09 & 33.61 \\
VideoLLM-online-8B~\cite{chen2024videollmonline} & 2 fps
& 35.99 & 28.45
& 20.79 & 22.22 & 18.80 & 12.18 & 17.73
& -- & -- & -- & -- & -- \\
Dispider-7B~\cite{qian2025dispider} & 1 fps
& 67.63 & 35.66
& 54.55 & 48.48 & 55.41 & 4.30 & 36.06
& 18.05 & 37.36 & 48.75 & 34.72 & 41.78 \\
TimeChat-Online-7B~\cite{yao2025timechatonline} & 1 fps
& 75.36 & --
& 58.60 & 53.90 & 62.80 & 9.10 & 42.00
& 32.50 & 36.50 & 40.00 & 36.40 & 45.60 \\
StreamAgent-7B~\cite{yang2025streamagent} & 1 fps
& -- & --
& 61.30 & 54.80 & 58.10 & 25.80 & 41.70
& 35.90 & 48.40 & 52.00 & 45.40 & 49.40 \\
StreamForest-7B~\cite{zeng2026streamforest} & 1 fps & 77.3 & -- & 61.2 & 58.9 & 64.9 & 32.3 & 52.0 & 32.8 & 70.6 & 57.1 & 53.5 & 55.6 \\
QueryStream-7B~\cite{zhang2026querystream} & 1 fps
& 75.32 & --
& 61.40 & 54.20 & 63.50 & 8.60 & 42.10
& 33.20 & 43.10 & 40.80 & 39.03 & 47.51 \\
HERMES-32B~\cite{zhang2026hermes} & 1 fps & 80.20 & -- & 71.93 & 55.56 & \underline{70.27} & 47.31 & 57.71 & -- & -- & -- & -- & -- \\
StreamOV-30B-A3B~\cite{xie2026streamov} & 1 fps & \textbf{86.2} & 68.6 & 79.5 & \underline{66.3} & \textbf{75.0} & 46.2 & \textbf{62.4} & 35.4 & \textbf{74.4} & \textbf{70.0} & 56.4 & 64.0 \\
\midrule
\rowcolor{ResultGroup}
\multicolumn{14}{l}{\textbf{Ours}} \\
\rowcolor{ResultOurs}
StreamEvolve-27B (w/o Evo) & 1 fps & 81.88 & \underline{76.30} & \textbf{83.66} & 64.98 & 62.84 & \textbf{57.53} & \underline{61.78} & 26.36 & 70.27 & 52.08 & 49.57 & 65.01 \\
\rowcolor{ResultOurs}
StreamEvolve-27B (H.D.) & 1 fps & \underline{83.04} & 75.90 & 81.96 & 65.66 & 66.89 & 50.54 & 61.03 & \underline{41.40} & 70.75 & 53.33 & 55.16 & \underline{66.05}  \\
\rowcolor{ResultOurs}
\textbf{StreamEvolve-27B} & 1 fps & 83.00 & \textbf{77.10} & \underline{82.52} & \textbf{69.36} & 65.54 & 47.85 & 60.92 & \textbf{41.55} & \underline{71.70} & 56.25 & \underline{56.50} & \textbf{66.64} \\
\bottomrule
\end{tabular}
\vspace{-4mm}
}
\endgroup
\end{table*}

%% file: Tables/ablation_development_compact.tex
\begin{table}[!tb]
\centering
\begingroup
\captionsetup{font=footnotesize,skip=3pt}
\caption{\textbf{Harness development ablations.} $\mathcal F$, $\mathcal D$, and $\mathcal P$ denote tools, descriptions, and skills.}
\renewcommand{\thesubtable}{(\alph{subtable})}
\setcounter{subtable}{0}
\begin{minipage}[t]{\columnwidth}
\centering
\fontsize{7.5}{8.5}\selectfont
\setlength{\tabcolsep}{1.8pt}
\renewcommand{\arraystretch}{0.96}
\setlength{\aboverulesep}{1pt}
\setlength{\belowrulesep}{1pt}
\newcommand{\compactAblationBody}{
\toprule
\multirow{2}{*}{Variant} & \multirow{2}{*}{RTP$\uparrow$}
& \multicolumn{5}{c}{HR$\uparrow$} \\
\cmidrule(lr){3-7}
& & Avg. & L1 & L2 & L3 & L4 \\
\midrule
\multicolumn{7}{@{}l}{\refstepcounter{subtable}\textbf{(a) Executor Input Settings}\label{tab:abl-inputs}} \\
Recent frames only        & \underline{49.0} & 38.8 & \underline{33.1} & 43.3 & 38.0 & 36.8 \\
Recent frames + guidance         & 47.9 & \underline{40.9} & \underline{33.1} & \underline{46.7} & \underline{40.8} & \textbf{38.5} \\
Recent frames + ASR              & \underline{49.0} & 39.0 & 31.5 & 45.8 & 34.8 & \textbf{38.5} \\
\rowcolor{ResultOurs}
Recent frames + ASR + guidance   & \textbf{53.2} & \textbf{41.7} & \textbf{34.3} & \textbf{47.9} & \textbf{42.4} & \underline{37.4} \\
\midrule
\multicolumn{7}{@{}l}{\refstepcounter{subtable}\textbf{(b) Compositional Harness Synthesis}\label{tab:abl-components}} \\
$\mathcal F$ only                          & 51.7 & 41.4 & 32.6 & \textbf{48.5} & 39.7 & \underline{39.0} \\
$\mathcal F+\mathcal P$    & \underline{52.5} & 39.7 & \textbf{34.8} & 46.1 & 37.5 & 35.2 \\
$\mathcal F+\mathcal D$    & \underline{52.5} & \underline{41.5} & 30.4 & 46.4 & \textbf{42.9} & \textbf{42.3} \\
\rowcolor{ResultOurs}
Full ($\mathcal F+\mathcal D+\mathcal P$)        & \textbf{53.2} & \textbf{41.7} & \underline{34.3} & \underline{47.9} & \underline{42.4} & 37.4 \\
\midrule
\multicolumn{7}{@{}l}{\refstepcounter{subtable}\textbf{(c) Memory-Grounded Failure Analysis}\label{tab:abl-diagnosis}} \\
w/o Memory check & 49.4 & 40.5 & 29.3 & \underline{47.6} & \underline{43.5} & 35.7 \\
w/o Frame-only QA & \underline{52.9} & \underline{40.6} & 31.5 & 45.2 & \textbf{44.0} & \underline{37.9} \\
w/o Time-hint rerun & 47.1 & 39.8 & \underline{32.6} & 46.1 & 38.6 & 36.8 \\
w/o Mechanism clustering  & 52.5 & 39.2 & 27.6 & 46.4 & 39.7 & 37.4 \\
w/o Instance masking & 51.3 & \underline{40.6} & 29.3 & 46.4 & 39.1 & \textbf{42.9} \\
\rowcolor{ResultOurs}
Full failure analysis & \textbf{53.2} & \textbf{41.7} & \textbf{34.3} & \textbf{47.9} & 42.4 & 37.4 \\
\bottomrule
}
\setbox0=\hbox{%
  \renewcommand{\label}[1]{}%
  \renewcommand{\refstepcounter}[1]{}%
  \begin{tabular}{@{}l*{6}{r}@{}}\compactAblationBody\end{tabular}%
}
\setlength{\tabcolsep}{\dimexpr\tabcolsep+(\linewidth-\wd0)/12\relax}
\begin{tabular}{@{}l*{6}{r}@{}}\compactAblationBody\end{tabular}
\end{minipage}
\endgroup
\end{table}

%% file: Tables/ablation_evaluation_compact.tex
\begin{table}[!tb]
\centering
\begingroup
\captionsetup{font=footnotesize,skip=3pt}
\caption{\textbf{Validation, memory access, and transfer.} Evo denotes the transferred harness without further evolution.}
\renewcommand{\thesubtable}{(\alph{subtable})}
\setcounter{subtable}{0}
\begin{minipage}[t]{\columnwidth}
\centering
\fontsize{7.5}{8.5}\selectfont
\setlength{\tabcolsep}{1.8pt}
\renewcommand{\arraystretch}{0.96}
\setlength{\aboverulesep}{1pt}
\setlength{\belowrulesep}{1pt}
\newcommand{\compactAblationBody}{
\toprule
\multirow{2}{*}{Variant} & \multirow{2}{*}{RTP$\uparrow$}
& \multicolumn{5}{c}{HR$\uparrow$} \\
\cmidrule(lr){3-7}
& & Avg. & L1 & L2 & L3 & L4 \\
\midrule
\multicolumn{7}{@{}l}{\refstepcounter{subtable}\textbf{(a) Controlled Candidate Validation}\label{tab:abl-validation}} \\
Pooled diagnosis (A+B) & \underline{50.2} & 39.5 & \underline{34.3} & \underline{45.2} & 40.8 & 33.0 \\
Fixed partition roles  & 49.8 & \underline{40.0} & \textbf{34.8} & 42.7 & \textbf{43.5} & \underline{36.8} \\
\rowcolor{ResultOurs}
Full candidate validation & \textbf{53.2} & \textbf{41.7} & \underline{34.3} & \textbf{47.9} & \underline{42.4} & \textbf{37.4} \\
\midrule
\multicolumn{7}{@{}l}{\refstepcounter{subtable}\textbf{(b) Compositional Memory Tools}\label{tab:abl-memory}} \\
w/o Text--graph access & 51.7 & 29.0 & \textbf{35.4} & 29.4 & 26.1 & 24.7 \\
w/o Stored-keyframe access & \textbf{54.4} & \underline{39.8} & 29.3 & 45.2 & 41.3 & \textbf{39.0} \\
w/o Visual-embedding access & 52.5 & \underline{39.8} & 29.8 & \underline{45.8} & \textbf{43.5} & 35.2 \\ 
\rowcolor{ResultOurs}
Full memory access  & \underline{53.2} & \textbf{41.7} & \underline{34.3} & \textbf{47.9} & \underline{42.4} & \underline{37.4} \\
\midrule
\multicolumn{7}{@{}l}{\refstepcounter{subtable}\textbf{(c) Cross-Model Harness Transfer}\label{tab:transfer}} \\
Qwen3.5-9B (w/o Evo) & 40.7 &  6.3 &  7.2 &  6.4 &  8.7 &  2.7 \\
Qwen3.5-9B (H.D.) & 39.2 & 22.2 & 16.6 & 25.8 & 22.3 & 21.4 \\
\rowcolor{ResultOurs}
Qwen3.5-9B (Evo) & 32.7 & 23.6 & 16.6 & 27.3 & 23.4 & 24.2 \\
Gemini-3.1-Flash-Lite (w/o Evo)   & 45.2 &  9.8 & 13.3 & 11.8 &  7.1 &  5.5 \\
Gemini-3.1-Flash-Lite (H.D.)   & \underline{47.1} & \textbf{30.4} & \underline{20.4} & \textbf{37.0} & \textbf{29.9} & \underline{29.1} \\
\rowcolor{ResultOurs}
Gemini-3.1-Flash-Lite (Evo) & \textbf{47.9} & \underline{29.9} & \textbf{23.2} & \underline{33.9} & \underline{28.3} & \textbf{30.8} \\
\bottomrule
}
\setbox0=\hbox{%
  \renewcommand{\label}[1]{}%
  \renewcommand{\refstepcounter}[1]{}%
  \begin{tabular}{@{}l*{6}{r}@{}}\compactAblationBody\end{tabular}%
}
\setlength{\tabcolsep}{\dimexpr\tabcolsep+(\linewidth-\wd0)/12\relax}
\begin{tabular}{@{}l*{6}{r}@{}}\compactAblationBody\end{tabular}
\end{minipage}
\endgroup
\end{table}

%% file: sec/5_conclusion.tex
\section{Conclusion}
We presented StreamEvolve, a framework for evolving memory-access harnesses. The Streaming Executor records tool-use trajectories, while the Failure Analyzer examines stored evidence and time-guided reruns to identify shared repair requirements. The Harness Synthesizer generates compositional tools and matching usage skills, and controlled validation compares complete candidates against fresh parent executions before promotion. Cross-benchmark experiments demonstrate the transferability of the evolved harness with model parameters and memory construction fixed, without raw-video replay. 
This work highlights memory-access evolution as a direction for improving evidence use in streaming video agents.
Future work will explore jointly improving memory retention and retrieval to address failures that cannot be resolved from stored evidence alone.

\section{LLM Usage Statement}
We used ChatGPT (OpenAI) and Claude Code (Anthropic) to support the preparation and implementation of this work. \textit{Text:} The authors prepared the initial manuscript drafts, and ChatGPT assisted with language polishing, revision, and organization. \textit{Related work:} ChatGPT assisted with literature searches, paper summaries, and bibliographic checks. \textit{Figures and tables:} ChatGPT assisted in creating and refining visual materials and table layouts based on sketches and detailed instructions provided by the authors. \textit{Code and experiments:} Claude Code implemented code and executed experiments according to author-designed protocols and instructions. \textit{Research ideas and experimental design:} The core research idea, methodological direction, and experimental designs originated from the authors, who directed the development and evaluation of the system. The LLM components used within the proposed framework are described separately in the methodology. The authors retain responsibility for the accuracy, originality, and integrity of the manuscript, implementation, and reported results.